\documentclass[letterpaper]{article} % DO NOT CHANGE THIS
\usepackage{aaai2027}
\usepackage[hyphens]{url}  % DO NOT CHANGE THIS
\usepackage{graphicx} % DO NOT CHANGE THIS
\usepackage{natbib}  % DO NOT CHANGE THIS AND DO NOT ADD ANY OPTIONS TO IT
\usepackage{caption} % DO NOT CHANGE THIS AND DO NOT ADD ANY OPTIONS TO IT
\usepackage{algorithm}
\usepackage{algorithmic}
\usepackage{multirow}
\usepackage{makecell}
\usepackage{amsmath}
\usepackage{amssymb}

\usepackage{newfloat}
\usepackage{listings}
\DeclareCaptionStyle{ruled}{labelfont=normalfont,labelsep=colon,strut=off} % DO NOT CHANGE THIS
\floatstyle{ruled}
\newfloat{listing}{tb}{lst}{}
\floatname{listing}{Listing}

\usepackage{booktabs}
\usepackage{arydshln}

\title{MIGS: Moving-Image-Guided Synthesis for Robust Multi-Sequence MRI Alignment under Acquisition Mismatch and Image Corruptions}

\author{
    Daniel Kim\textsuperscript{\rm 1},
    Yoonseok Choi\textsuperscript{\rm 1},
    Dong-Hyun Kim\textsuperscript{\rm 1}\corresponding,
    Kanghyun Ryu\textsuperscript{\rm 2,3}\corresponding
}

\affiliations{
    \textsuperscript{\rm 1}
    Department of Electrical and Electronic Engineering,
    Yonsei University, Seoul, Republic of Korea\\
    \textsuperscript{\rm 2}
    Intelligence and Interaction Research Center,
    Korea Institute of Science and Technology,
    Seoul, Republic of Korea\\
    \textsuperscript{\rm 3}
    AI-Robotics, KIST School,
    University of Science and Technology,
    Seoul, Republic of Korea\\
    \{danny4159, yoonseokchoi, donghyunkim\}@yonsei.ac.kr, khryu@kist.re.kr
}

\begin{document}

\maketitle

\begin{abstract}
Multi-sequence MRI offers complementary tissue contrasts, but images acquired with different pulse sequences often remain misaligned because of differences in acquisition protocols, patient motion, and imaging artifacts. Through-plane resolution mismatch between isotropic 3D and anisotropic 2D multi-slice acquisitions, together with moving-image degradation, destabilizes dense correspondence estimation and limits conventional deformable registration. We propose MIGS, a Moving-Image-Guided Synthesis framework that corrects residual misalignment through image synthesis rather than dense deformable registration. After initial rigid registration, MIGS uses the fixed image as an anatomical reference and applies Slice-Window Attention (SWA) to aggregate relevant contrast from a 2.5D moving-image stack. The resulting coarse Contrast Guidance Map (CGM) spatially modulates the multi-scale features of the synthesis network. Self-supervised training combines a structural consistency loss with a contextual appearance-preservation loss and requires no pixel-aligned targets. On controlled and real-world benchmarks, MIGS surpasses state-of-the-art registration methods, including Anatomix and ConvexAdam, across multiple alignment metrics while better preserving moving-image sharpness, generalizes to unseen degradations, and provides aligned training targets that improve downstream supervised synthesis.
\end{abstract}

\begin{links}
    \link{Code}{https://github.com/danny4159/MIGS}
\end{links}


% In the preamble:
% Use 2 to display section and subsection numbers, e.g., 3.1, 3.2.
\setcounter{secnumdepth}{2}

\section{Introduction}
\begin{figure}[t]
\centering
\includegraphics[width=\columnwidth]{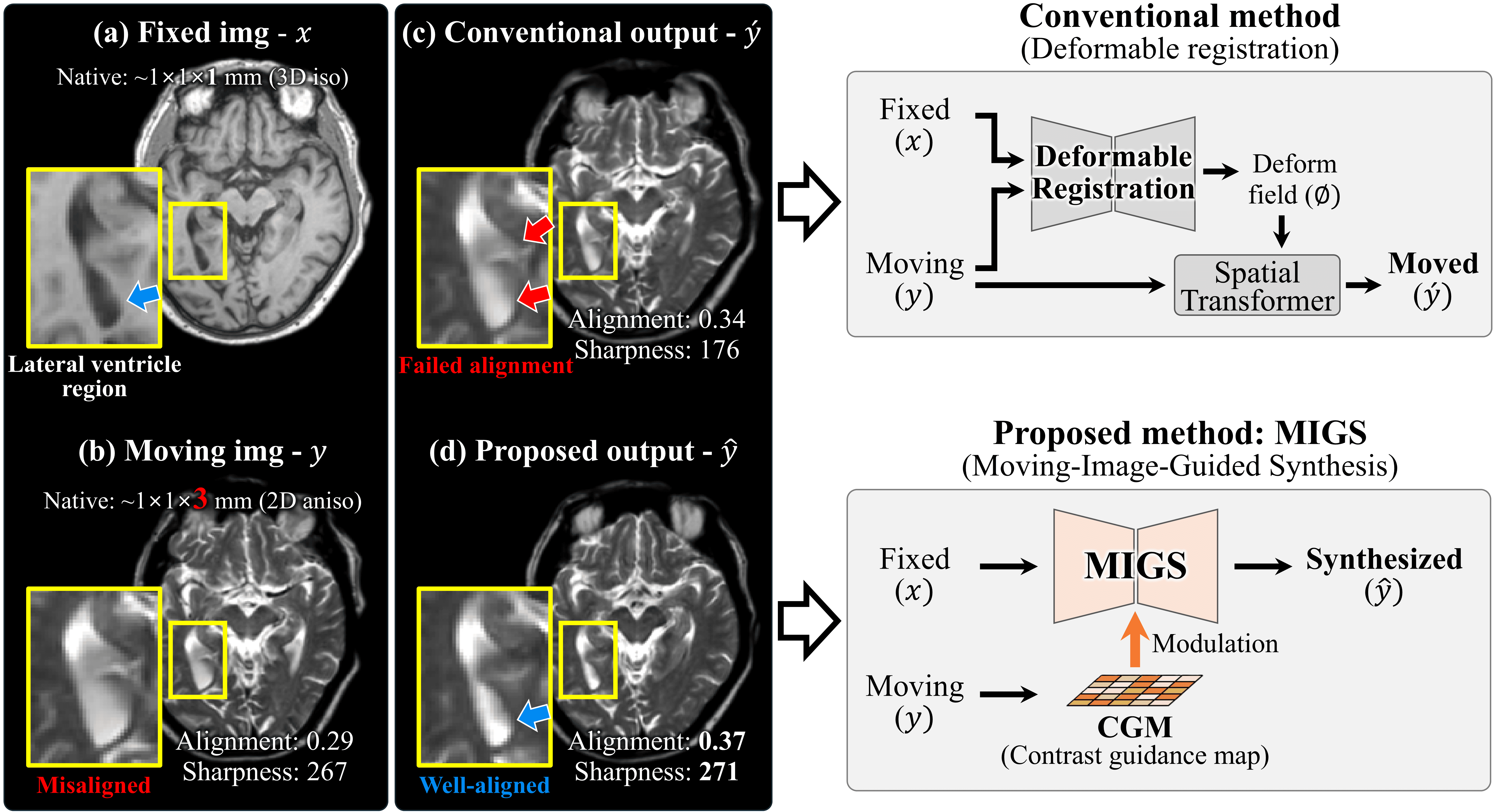}
\caption{Comparison of conventional deformable registration (ConvexAdam) and the proposed method (MIGS) under through-plane resolution mismatch. The moving image in (b) is shown after rigid registration. Alignment is measured by gradient correlation with the fixed image. Sharpness closer to the moving-image value indicates better preservation.}
\label{fig:motivation}
\end{figure}

Multi-sequence MRI enables a richer analysis of anatomical structures and tissue characteristics by leveraging the complementary tissue contrasts provided by different pulse sequences. To jointly analyze these images or use them for downstream learning, corresponding anatomy must be spatially aligned~\cite{sotiras2013deformable}. In practice, however, residual misalignment frequently arises from differences in acquisition protocols, patient motion, and physiological changes~\cite{hill2001medical}. Alignment becomes particularly difficult under through-plane resolution mismatch, where one sequence is obtained with an isotropic 3D volumetric acquisition and another with an anisotropic 2D multi-slice acquisition, or when the moving image is degraded by motion and imaging artifacts~\cite{zhao2016effects, nenoff2023review}.

Multi-sequence MRI alignment typically begins with rigid or affine registration, followed by deformable registration to correct residual misalignment. Existing deformable registration methods improve cross-modal matching using MIND-based structural descriptors in ConvexAdam~\cite{heinrich2012mind,siebert2024convexadam} or learned anatomical representations in Anatomix~\cite{dey2025learning}. However, these methods still rely on dense correspondence estimation, which can become unreliable when resolution mismatch or corruption obscures anatomical evidence, leaving residual errors around complex anatomical structures such as ventricular boundaries and cortical folds (Fig.~\ref{fig:motivation}(c)).

To address these limitations, we propose Moving-Image-Guided Synthesis (MIGS). After initial rigid registration, MIGS performs secondary alignment through image synthesis rather than dense deformable registration. Our design is motivated by the observation that the same anatomical structure may still appear at slightly different locations in the fixed and moving images. For each fixed-image location, Slice-Window Attention (SWA) searches for relevant moving-image contrast within local in-plane windows across adjacent slices, using a single attention distribution over all candidates. The resulting coarse Contrast Guidance Map (CGM) spatially modulates the synthesis network's multi-scale features so that the generated image reflects the moving-image contrast and preserves the fixed-image structure.

Because pixel-aligned targets are difficult to obtain in real multi-sequence MRI, MIGS is trained in a self-supervised manner by combining a PatchNCE-based structural consistency loss~\cite{park2020contrastive} with a contextual appearance-preservation loss~\cite{mechrez2018contextual}. We evaluate MIGS on IXI under simulated misalignment and acquisition degradation, and test its robustness to motion artifacts, Gibbs ringing, and ghosting introduced only at test time. We also evaluate anatomical alignment on MRBrainS18 under native acquisition mismatch. Finally, we examine whether training with MIGS-aligned targets improves downstream supervised synthesis.

The main contributions of this work are as follows:
\begin{itemize}
    \item We propose MIGS, a synthesis-based alignment framework that addresses residual misalignment in multi-sequence MRI without dense deformable registration.
    \item We introduce SWA, which jointly searches local in-plane windows across adjacent moving slices and aggregates the relevant contrast for each fixed-image location.
    \item We train MIGS without pixel-aligned targets and validate it under simulated and real-world acquisition mismatch, unseen moving-image degradations, and downstream synthesis using MIGS-aligned targets.
\end{itemize}

% \caption{Motivation example under through-plane resolution mismatch and inter-contrast misalignment.
% (a) Fixed T2w image and (b) moving T1w image with a larger slice thickness are shown.
% Resampling the moving image to the fixed resolution introduces through-plane partial-volume artifacts (PVAs).
% (c) Initial rigid/affine registration provides coarse pre-alignment, leaving residual misalignment and PVAs.
% Secondary alignment results are shown for (d) non-rigid registration using Anatomix+ConvexAdam, (e) image synthesis using MUNIT, and (f) the proposed method.
% The numbers indicate the Gradient Correlation (GC) with the fixed image.}
\begin{figure*}[t]
\centering
\includegraphics[width=0.82\textwidth]{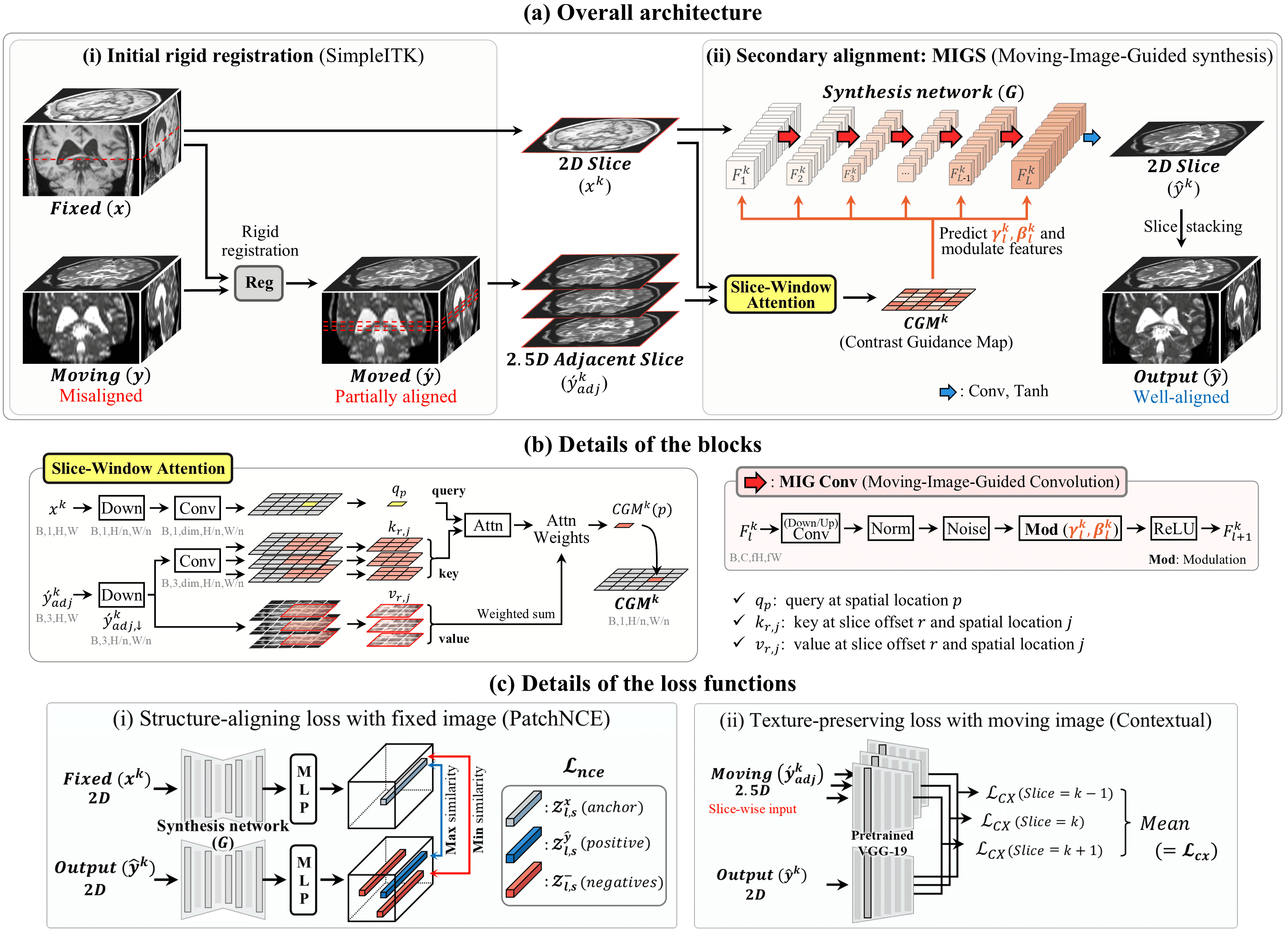}
\caption{Overview of the proposed framework and detailed illustrations.}
\label{fig:overall_architecture}
\end{figure*}

\section{Related Work}

\subsection{Multimodal Registration}

Multimodal deformable registration has evolved by improving the matching criteria used to estimate anatomical correspondence across contrasts. SyN~\cite{avants2008symmetric}, a classical diffeomorphic registration method, iteratively optimizes deformation using image similarity measures. MIND~\cite{heinrich2012mind} introduced local structural descriptors that are less sensitive to modality differences, and ConvexAdam built on this paradigm with an efficient optimization framework for dense registration~\cite{siebert2024convexadam}. Recently, methods such as Anatomix~\cite{dey2025learning} have pretrained modality-robust anatomical representations using synthetic volumes, whereas INNReg~\cite{guo2024unsupervised} performs registration after mapping multimodal images to a common appearance domain. However, these methods rely on dense correspondence estimation between the fixed and moving images, which can become unstable when acquisition-resolution mismatch or moving-image corruption causes corresponding anatomical evidence to be missing or ambiguous.

\subsection{Local and Cross-Slice Attention}

Vision Transformer research has expanded from global self-attention toward local attention operators that improve computational efficiency while preserving locality~\cite{liu2021swin,hassani2023neighborhood}. This use of local attention motivates our approach to aggregating moving-image contrast within a limited neighborhood. In volumetric medical imaging, several studies have also extended attention across slices to exploit through-plane context~\cite{yan2022after,hung2022cat}. However, these methods primarily focus on improving segmentation representations by aggregating learned features within the same modality. In contrast, SWA performs cross-attention between images with different contrasts and jointly searches across the slice axis and in-plane local neighborhoods within a single attention distribution.

\subsection{Conditional Feature Modulation for Synthesis}

In conditional image generation, affine modulation has been used to inject external conditions into intermediate features, as exemplified by FiLM~\cite{perez2018film} and AdaIN~\cite{huang2017arbitrary}. SPADE~\cite{park2019semantic} enabled spatially precise generation control by predicting spatially varying affine parameters from semantic layouts aligned with the output image. In multi-sequence MRI, however, the moving image may remain misaligned with the fixed anatomy even after rigid registration. RbG~\cite{kim2025cross} addresses such misalignment through two stages of synthesis and refinement for each 2D slice pair. To address through-plane mismatch, MIGS aggregates contrast across adjacent moving slices into a coarse guidance map that spatially modulates features in a single synthesis stage.

\section{Method}

\subsection{Overview of the Proposed Framework}

Our goal is to synthesize an image with the anatomy of the fixed image and the contrast of the moving image. As illustrated in Fig.~\ref{fig:overall_architecture}(a), we first perform 3D rigid registration using SimpleITK and resample the moving image onto the fixed-image grid. This corrects global differences in position and orientation, but local misalignment may remain.

MIGS addresses this residual misalignment through synthesis. The fixed slice provides the anatomical input to the synthesis network $G$, while Slice-Window Attention (SWA) aggregates relevant contrast from local in-plane windows across adjacent moving slices to form a Contrast Guidance Map (CGM). The CGM spatially modulates the features of $G$ during synthesis.

\subsection{Slice-Window Attention (SWA)}

SWA constructs a CGM by aggregating relevant moving-image contrast for each fixed-image location. As shown in Fig.~\ref{fig:overall_architecture}(b), we downsample both the $k$-th 2D fixed slice $x^k$ and the rigidly aligned 2.5D moving stack $\acute{y}_{\mathrm{adj}}^k$. This downsampling reduces SWA's reliance on precise alignment between the fixed and moving images by emphasizing regional contrast over fine spatial details.

The downsampled fixed slice is used as the query, while the moving stack provides the keys and values. A $1\times1$ convolution projects the fixed slice into a query map, and a shared $1\times1$ convolution is independently applied to each moving slice to obtain its key map. The moving slices are therefore not mixed before attention, preserving the in-plane fidelity of each slice, particularly for 2D anisotropic acquisitions.

Let $p$ denote an arbitrary spatial location in the query map and $\mathcal{N}_u(p)$ denote a local $u\times u$ spatial neighborhood centered at $p$. The slice offset is denoted by $r\in\{-m,\ldots,m\}$, and the moving-stack size is $K=2m+1$. Unless otherwise stated, we set $m=1$ ($K=3$) and $u=3$. Each query is compared with $Ku^2$ candidates across the slice and spatial dimensions. The attention score is defined as
\begin{equation}
e_{p,r,j}
=
\tau\,\bar{\mathbf{q}}_{p}^{\top}\bar{\mathbf{k}}_{r,j},
\quad
j\in\mathcal{N}_u(p),\;
r\in\{-m,\ldots,m\},
\label{eq:swa_score}
\end{equation}
where $\bar{\mathbf{q}}_{p}$ and $\bar{\mathbf{k}}_{r,j}$ are the $L_2$-normalized query and key vectors, respectively. The learnable inverse temperature $\tau$ controls the sharpness of the attention distribution. A single softmax is applied over all joint slice--spatial candidates:
\begin{equation}
\alpha_{p,r,j}
=
\frac{\exp(e_{p,r,j})}
{\displaystyle
\sum_{r'=-m}^{m}
\sum_{j'\in\mathcal{N}_u(p)}
\exp(e_{p,r',j'})
}.
\label{eq:swa_attention}
\end{equation}

Unlike standard cross-attention, SWA applies learned projections only to queries and keys. To guide synthesis with regional contrast from the moving image, we use the downsampled intensities in $\acute{y}_{\mathrm{adj},\downarrow}^{k}$ directly as values. Specifically,
\begin{equation}
v_{r,j}
=
\left[\acute{y}_{\mathrm{adj},\downarrow}^{k}\right]_{r,j},
\quad
\mathrm{CGM}^{k}(p)
=
\sum_{r=-m}^{m}
\sum_{j\in\mathcal{N}_u(p)}
\alpha_{p,r,j}v_{r,j}.
\label{eq:cgm}
\end{equation}

\begin{table*}[t]
    \centering
    \begin{minipage}{\textwidth}
    \centering
    \resizebox{\textwidth}{!}{
    {\fontsize{7pt}{8pt}\selectfont
    \renewcommand{\arraystretch}{1.2}
    \begin{tabular}{ccc|ccccccc}
          Types & Methods & Initial Registration
          & Dice $\uparrow$ & HD95 $\downarrow$
          & \hspace{2pt}SSIM $\uparrow$
          & \hspace{2pt}PSNR $\uparrow$
          & \hspace{2pt}LPIPS ($\times 10$) $\downarrow$
          & $z$-diff. MAE ($\times 100$) $\downarrow$
          & Sharpness \\
    \hline

          Simulated & Moving img
          &
          & 0.59\textsubscript{\tiny $\pm$0.11}
          & 3.04\textsubscript{\tiny $\pm$2.19}
          & 0.69\textsubscript{\tiny $\pm$0.03}
          & 18.7\textsubscript{\tiny $\pm$1.1}
          & 1.31\textsubscript{\tiny $\pm$0.19}
          & 8.23\textsubscript{\tiny $\pm$0.88}
          & 276.0\textsubscript{\tiny $\pm$50.1}\,(+0.0)\\
    \hline

          \multirow{6}{*}{Registration (3D)}
          & Rigid (SimpleITK)
          & -
          & 0.69\textsubscript{\tiny $\pm$0.12}
          & 2.47\textsubscript{\tiny $\pm$2.60}
          & 0.72\textsubscript{\tiny $\pm$0.02}
          & 19.9\textsubscript{\tiny $\pm$0.7}
          & 1.40\textsubscript{\tiny $\pm$0.15}
          & 6.50\textsubscript{\tiny $\pm$0.77}
          & 212.5\textsubscript{\tiny $\pm$46.1}\,(-63.5)\\

          & SyN
          & Rigid
          & 0.76\textsubscript{\tiny $\pm$0.04}
          & 2.93\textsubscript{\tiny $\pm$0.62}
          & 0.71\textsubscript{\tiny $\pm$0.03}
          & 19.4\textsubscript{\tiny $\pm$1.0}
          & 1.61\textsubscript{\tiny $\pm$0.14}
          & 6.26\textsubscript{\tiny $\pm$0.67}
          & 156.4\textsubscript{\tiny $\pm$30.3}\,(-119.6)\\

          & ConvexAdam (TMI'25)
          & Rigid
          & 0.83\textsubscript{\tiny $\pm$0.04}
          & 1.44\textsubscript{\tiny $\pm$0.82}
          & 0.76\textsubscript{\tiny $\pm$0.02}
          & 20.9\textsubscript{\tiny $\pm$0.7}
          & 1.51\textsubscript{\tiny $\pm$0.14}
          & \textbf{5.63}\textsubscript{\tiny $\pm$0.87}
          & 165.3\textsubscript{\tiny $\pm$30.9}\,(-110.7)\\

          & Anatomix (ICLR'25)
          & Rigid
          & 0.82\textsubscript{\tiny $\pm$0.12}
          & 1.68\textsubscript{\tiny $\pm$2.64}
          & 0.76\textsubscript{\tiny $\pm$0.02}
          & 21.1\textsubscript{\tiny $\pm$0.7}
          & 1.60\textsubscript{\tiny $\pm$0.14}
          & \textbf{5.63}\textsubscript{\tiny $\pm$0.87}
          & 170.8\textsubscript{\tiny $\pm$31.5}\,(-105.2)\\

          & multiGradICON (WBIR'24)
          & Rigid
          & 0.59\textsubscript{\tiny $\pm$0.15}
          & 5.57\textsubscript{\tiny $\pm$3.23}
          & 0.66\textsubscript{\tiny $\pm$0.03}
          & 17.2\textsubscript{\tiny $\pm$0.9}
          & 1.61\textsubscript{\tiny $\pm$0.21}
          & 7.26\textsubscript{\tiny $\pm$0.78}
          & 266.3\textsubscript{\tiny $\pm$51.5}\,(-9.7)\\

          & MMreg (MICCAI'26)
          & Rigid
          & 0.79\textsubscript{\tiny $\pm$0.14}
          & 1.86\textsubscript{\tiny $\pm$2.65}
          & 0.74\textsubscript{\tiny $\pm$0.03}
          & 20.7\textsubscript{\tiny $\pm$1.2}
          & 1.34\textsubscript{\tiny $\pm$0.19}
          & 5.98\textsubscript{\tiny $\pm$0.78}
          & 184.9\textsubscript{\tiny $\pm$36.0}\,(-91.1)\\

          \noalign{\global\arrayrulewidth=0.25pt}
          \cdashline{1-10}[1pt/2pt]
          \noalign{\global\arrayrulewidth=0.4pt}
          
          Registration (2D)& INNReg (ECCV'24)
          & Rigid
          & 0.72\textsubscript{\tiny $\pm$0.14}
          & 2.73\textsubscript{\tiny $\pm$3.65}
          & 0.67\textsubscript{\tiny $\pm$0.05}
          & 18.2\textsubscript{\tiny $\pm$1.7}
          & 1.46\textsubscript{\tiny $\pm$0.28}
          & 7.33\textsubscript{\tiny $\pm$0.70}
          & 393.1\textsubscript{\tiny $\pm$112.5}\,(+117.1)\\
    \hline

          \multirow{5}{*}{\makecell[c]{Synthesis (2D)\\[-1pt]{\tiny w/o moving-image guide}}}
          & UNIT (NeurIPS'17)
          & Rigid
          & 0.65\textsubscript{\tiny $\pm$0.02}
          & 2.29\textsubscript{\tiny $\pm$0.23}
          & 0.65\textsubscript{\tiny $\pm$0.02}
          & 17.7\textsubscript{\tiny $\pm$0.5}
          & 1.67\textsubscript{\tiny $\pm$0.09}
          & 7.59\textsubscript{\tiny $\pm$0.77}
          & 149.4\textsubscript{\tiny $\pm$21.6}\,(-126.6)\\

          & MUNIT (ECCV'18)
          & Rigid
          & 0.66\textsubscript{\tiny $\pm$0.03}
          & 2.45\textsubscript{\tiny $\pm$0.42}
          & 0.65\textsubscript{\tiny $\pm$0.02}
          & 17.5\textsubscript{\tiny $\pm$0.4}
          & 1.56\textsubscript{\tiny $\pm$0.09}
          & 7.76\textsubscript{\tiny $\pm$0.71}
          & 251.7\textsubscript{\tiny $\pm$27.5}\,(-24.3)\\

          & SynDiff (TMI'23)
          & Rigid
          & 0.73\textsubscript{\tiny $\pm$0.02}
          & 1.75\textsubscript{\tiny $\pm$0.22}
          & 0.70\textsubscript{\tiny $\pm$0.02}
          & 18.8\textsubscript{\tiny $\pm$0.6}
          & 1.53\textsubscript{\tiny $\pm$0.15}
          & 8.30\textsubscript{\tiny $\pm$0.75}
          & 260.3\textsubscript{\tiny $\pm$35.0}\,(-15.7)\\

          & I2I-Galip (MIDL'25)
          & Rigid
          & 0.80\textsubscript{\tiny $\pm$0.03}
          & 1.32\textsubscript{\tiny $\pm$0.22}
          & 0.73\textsubscript{\tiny $\pm$0.03}
          & 19.9\textsubscript{\tiny $\pm$0.9}
          & 1.14\textsubscript{\tiny $\pm$0.16}
          & 7.02\textsubscript{\tiny $\pm$0.90}
          & 299.5\textsubscript{\tiny $\pm$50.1}\,(+23.5)\\

          & CRAViM (MICCAI'25)
          & Rigid
          & 0.78\textsubscript{\tiny $\pm$0.02}
          & 1.36\textsubscript{\tiny $\pm$0.15}
          & 0.72\textsubscript{\tiny $\pm$0.03}
          & 19.4\textsubscript{\tiny $\pm$1.0}
          & 1.20\textsubscript{\tiny $\pm$0.19}
          & 7.14\textsubscript{\tiny $\pm$0.86}
          & 281.7\textsubscript{\tiny $\pm$48.7}\,(+5.7)\\

          \noalign{\global\arrayrulewidth=0.25pt}
          \cdashline{1-10}[1pt/2pt]
          \noalign{\global\arrayrulewidth=0.4pt}

          \multirow{2}{*}{\makecell[c]{Synthesis (2.5D)\\[-1pt]{\tiny with moving-image guide}}}
          & Proposed
          & Rigid
          & \textbf{0.86}\textsubscript{\tiny $\pm$0.02}
          & \textbf{1.08}\textsubscript{\tiny $\pm$0.08}
          & \textbf{0.78}\textsubscript{\tiny $\pm$0.03}
          & \textbf{21.3}\textsubscript{\tiny $\pm$1.0}
          & \textbf{1.06}\textsubscript{\tiny $\pm$0.12}
          & 6.25\textsubscript{\tiny $\pm$1.07}
          & 280.1\textsubscript{\tiny $\pm$53.3}\,\textbf{(+4.1)}\\

          & Proposed
          & Rigid + ConvexAdam
          & 0.85\textsubscript{\tiny $\pm$0.02}
          & 1.37\textsubscript{\tiny $\pm$0.22}
          & 0.76\textsubscript{\tiny $\pm$0.02}
          & 20.8\textsubscript{\tiny $\pm$0.7}
          & 1.34\textsubscript{\tiny $\pm$0.11}
          & 6.03\textsubscript{\tiny $\pm$1.01}
          & 217.8\textsubscript{\tiny $\pm$36.4}\,(-58.2)\\
    \hline

    \end{tabular}
    }
    }
    \caption{Quantitative comparison on IXI. Dice and HD95 assess anatomical alignment with the fixed T1. SSIM, PSNR, and LPIPS assess fidelity to the reference-aligned T2. The $z$-difference MAE assesses through-plane consistency with this reference by comparing slice-to-slice intensity changes. Sharpness values closer to that of the moving T2 indicate better preservation.}
    \label{tab:ixi}
    \end{minipage}
\end{table*}

\begin{figure*}[t]
\centering
\includegraphics[width=0.78\textwidth]{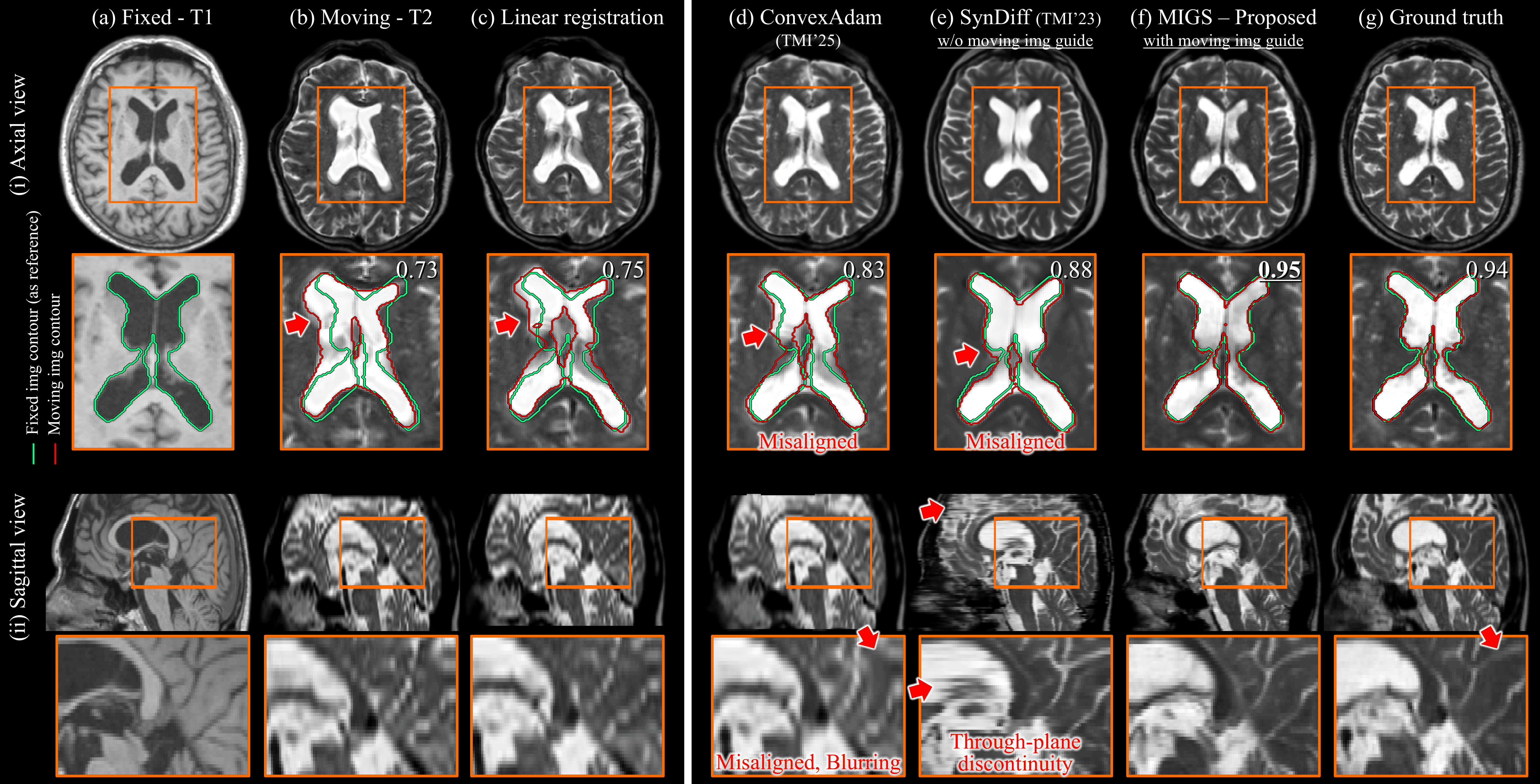}
\caption{Qualitative comparison on IXI. (d) and (e) show deformable registration and image synthesis, respectively. Numbers in the zoomed axial views indicate Dice scores.}
\label{fig:ixi_compare}
\end{figure*}

\subsection{Spatially Adaptive Synthesis with MIG Conv}

The synthesis network $G$ takes the fixed slice $x^k$ as its source input and anatomical reference. During synthesis, the CGM spatially modulates the intermediate features of $G$ to incorporate moving-image contrast.

At each layer $l$, the CGM is resized to the corresponding feature resolution using nearest-neighbor interpolation. A shared $3\times3$ convolution captures local contrast patterns in the resized CGM, followed by two separate $3\times3$ convolutions that predict spatially varying affine parameters $\gamma_l^k$ and $\beta_l^k$. This design is inspired by spatially adaptive normalization~\cite{park2019semantic}, but uses the moving-image-derived CGM rather than a semantic layout as the conditioning signal.

The affine parameters are injected through Moving-Image-Guided Convolution (MIG Conv) blocks. As illustrated in Fig.~\ref{fig:overall_architecture}(b), each MIG Conv block extends a conventional convolutional block with learnable Gaussian noise injection and CGM-based modulation. Inspired by StyleGAN~\cite{karras2019style}, we inject Gaussian noise to model stochastic fine-scale variations, while the CGM-derived parameters spatially adjust the feature scale and bias:
\begin{equation}
F_{l+1}^{k}
=
\sigma\left(
\gamma_l^k\odot\tilde{F}_l^k+\beta_l^k
\right),
\label{eq:mig_conv}
\end{equation}
where $\tilde{F}_l^k$ denotes the feature after convolution, normalization, and noise injection, $\odot$ denotes element-wise multiplication, and $\sigma$ is the nonlinear activation function.

The network generates a 2D output $\hat{y}^k$ that preserves the fixed-image structure while reflecting the moving-image contrast. The slice-wise outputs are stacked to reconstruct the final 3D volume.

\subsection{Self-Supervised Learning Objective}

Because pixel-aligned multi-contrast targets are difficult to obtain, we train MIGS using self-supervision. Its objective combines PatchNCE~\cite{park2020contrastive} for fixed-anatomy preservation, contextual loss~\cite{mechrez2018contextual} for moving-image appearance preservation, and adversarial loss for moving-domain fidelity.

\paragraph{Structure-aligning loss.}
PatchNCE encourages the synthesized output $\hat{y}^k$ to preserve the spatial structure of the fixed slice $x^k$. Features sampled from the same spatial location form a positive pair, whereas features from different locations are used as negatives.

We denote the MLP-projected features at location $s$ of layer $l$ by
$z_{l,s}^{x}=z_l^{(s)}(x^k)$ and
$z_{l,s}^{\hat{y}}=z_l^{(s)}(\hat{y}^k)$, and define the negative set as
$\mathcal{Z}_{l,s}^{-}=\{z_{l,s'}^{\hat{y}}\}_{s'\neq s}$.
The loss is defined as
\begin{equation}
\mathcal{L}_{\mathrm{nce}}
=
\frac{1}{|\mathcal{S}|P}
\sum_{l\in\mathcal{S}}
\sum_{s=1}^{P}
\ell_{\mathrm{NCE}}
\left(
z_{l,s}^{x},
z_{l,s}^{\hat{y}},
\mathcal{Z}_{l,s}^{-}
\right),
\label{eq:patchnce}
\end{equation}
where $\mathcal{S}$ denotes the selected synthesis-network layers and $P$ is the number of sampled spatial locations per layer. The same locations are sampled from the fixed image and synthesized output.

\paragraph{Texture-preserving loss.}
Contextual loss matches output and moving-image features across spatial locations, allowing appearance preservation despite residual misalignment. For each synthesized slice, we compute the loss against each moving slice and average over the stack:
\begin{equation}
\mathcal{L}_{\mathrm{cx}}
=
\frac{1}{K}
\sum_{r=-m}^{m}
\mathcal{L}_{\mathrm{CX}}
\left(
\left[\acute{y}_{\mathrm{adj}}^k\right]_r,
\hat{y}^k
\right),
\label{eq:contextual_loss}
\end{equation}
where $\left[\acute{y}_{\mathrm{adj}}^k\right]_r$ denotes the moving slice at relative offset $r$, and $\mathcal{L}_{\mathrm{CX}}$ denotes the standard contextual loss computed over selected pretrained VGG-19 feature layers using relative cosine distances. This loss encourages the synthesized image to preserve the moving-image appearance without requiring precise pixel-wise alignment.

\begin{table}[t]
\centering
\begin{minipage}{\columnwidth}
    \centering
    \resizebox{1.0\columnwidth}{!}{
    {\fontsize{7pt}{8pt}\selectfont
    \renewcommand{\arraystretch}{1.2}
    \begin{tabular}{cc|cccc}
    \hline
    Artifact & Methods
    & \hspace{2pt}Dice $\uparrow$
    & \hspace{2pt}SSIM $\uparrow$
    & \hspace{2pt}PSNR $\uparrow$
    & \hspace{2pt}LPIPS ($\times 10$) $\downarrow$ \\
    \hline

    \multirow{3}{*}{\makecell{5-mm slice\\thickness\\(Partial-volume)}} & Moving img
    & 0.57\textsubscript{\tiny $\pm$0.09}
    & 0.69\textsubscript{\tiny $\pm$0.03}
    & 19.1\textsubscript{\tiny $\pm$0.9}
    & 1.26\textsubscript{\tiny $\pm$0.13}\\

    & ConvexAdam
    & 0.74\textsubscript{\tiny $\pm$0.04}
    & 0.73\textsubscript{\tiny $\pm$0.02}
    & 20.1\textsubscript{\tiny $\pm$0.5}
    & 1.56\textsubscript{\tiny $\pm$0.12}\\

    & Proposed
    & \textbf{0.85}\textsubscript{\tiny $\pm$0.02}
    & \textbf{0.78}\textsubscript{\tiny $\pm$0.03}
    & \textbf{21.6}\textsubscript{\tiny $\pm$1.0}
    & \textbf{1.12}\textsubscript{\tiny $\pm$0.11}\\
    \hline

    \multirow{3}{*}{Motion} & Moving img
    & 0.52\textsubscript{\tiny $\pm$0.11}
    & 0.63\textsubscript{\tiny $\pm$0.03}
    & 18.7\textsubscript{\tiny $\pm$1.1}
    & 2.18\textsubscript{\tiny $\pm$0.17}\\

    & ConvexAdam
    & 0.66\textsubscript{\tiny $\pm$0.08}
    & 0.65\textsubscript{\tiny $\pm$0.02}
    & 16.4\textsubscript{\tiny $\pm$0.7}
    & 3.45\textsubscript{\tiny $\pm$0.14}\\

    & Proposed
    & \textbf{0.85}\textsubscript{\tiny $\pm$0.02}
    & \textbf{0.77}\textsubscript{\tiny $\pm$0.03}
    & \textbf{21.2}\textsubscript{\tiny $\pm$1.2}
    & \textbf{1.10}\textsubscript{\tiny $\pm$0.12}\\
    \hline

    \multirow{3}{*}{Gibbs ringing} & Moving img
    & 0.62\textsubscript{\tiny $\pm$0.12}
    & 0.69\textsubscript{\tiny $\pm$0.03}
    & 19.4\textsubscript{\tiny $\pm$1.2}
    & 2.39\textsubscript{\tiny $\pm$0.21}\\

    & ConvexAdam
    & 0.78\textsubscript{\tiny $\pm$0.05}
    & 0.70\textsubscript{\tiny $\pm$0.02}
    & 17.0\textsubscript{\tiny $\pm$0.9}
    & 3.48\textsubscript{\tiny $\pm$0.19}\\

    & Proposed
    & \textbf{0.86}\textsubscript{\tiny $\pm$0.02}
    & \textbf{0.79}\textsubscript{\tiny $\pm$0.03}
    & \textbf{21.6}\textsubscript{\tiny $\pm$1.2}
    & \textbf{1.08}\textsubscript{\tiny $\pm$0.16}\\
    \hline

    \multirow{3}{*}{Ghosting} & Moving img
    & 0.63\textsubscript{\tiny $\pm$0.12}
    & 0.64\textsubscript{\tiny $\pm$0.03}
    & 18.6\textsubscript{\tiny $\pm$1.1}
    & 1.82\textsubscript{\tiny $\pm$0.23}\\

    & ConvexAdam
    & 0.79\textsubscript{\tiny $\pm$0.06}
    & 0.70\textsubscript{\tiny $\pm$0.03}
    & 18.3\textsubscript{\tiny $\pm$0.7}
    & 2.65\textsubscript{\tiny $\pm$0.14}\\

    & Proposed
    & \textbf{0.86}\textsubscript{\tiny $\pm$0.02}
    & \textbf{0.79}\textsubscript{\tiny $\pm$0.03}
    & \textbf{21.6}\textsubscript{\tiny $\pm$1.2}
    & \textbf{1.08}\textsubscript{\tiny $\pm$0.16}\\
    \hline
    \end{tabular}
    }
    }
    \caption{Quantitative robustness to unseen moving-image corruptions on the IXI dataset. Each corruption was applied to the misaligned T2 moving images.}
    \label{tab:artifact_robustness}
\end{minipage}
\end{table}

\begin{figure*}[t]
\centering
\includegraphics[width=0.85\textwidth]{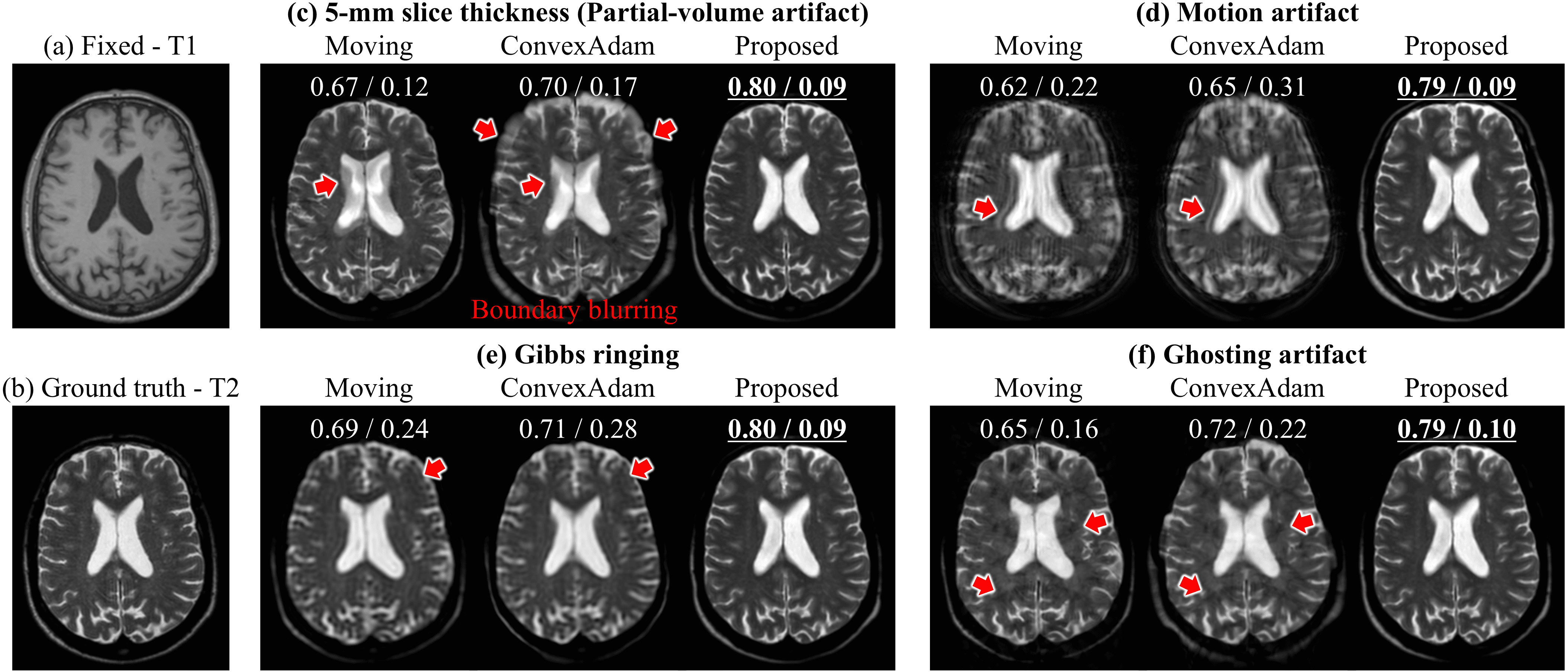}
\caption{Qualitative results under unseen corruptions on IXI. Corruptions were applied to the misaligned T2 moving images, and ConvexAdam is the best deformable registration baseline. Values indicate SSIM/LPIPS (higher/lower is better).}
\label{fig:artifact_simulation}
\end{figure*}

We additionally employ a PatchGAN-based least-squares GAN loss~\cite{isola2017image,mao2017least} to improve moving-domain fidelity. The center slice of the 2.5D moving stack is used as the real image for the discriminator. The final self-supervised objective is
\begin{equation}
\mathcal{L}_{\mathrm{self}}
=
\lambda_{\mathrm{nce}}\mathcal{L}_{\mathrm{nce}}
+
\lambda_{\mathrm{cx}}\mathcal{L}_{\mathrm{cx}}
+
\lambda_{\mathrm{gan}}\mathcal{L}_{\mathrm{gan}}.
\label{eq:self_supervised_objective}
\end{equation}

\section{Experiments}

\subsection{Datasets and Preprocessing}

\paragraph{Controlled IXI setting.}
IXI contains T1- and T2-weighted brain MRI scans acquired from healthy subjects. Both contrasts have similar near-isotropic resolutions of approximately $1\times1\times1~\mathrm{mm}$~\cite{ixi}. Given this minimal resolution mismatch, we treated the T2 image rigidly registered to the fixed T1 image as the reference-aligned ground truth. We retrospectively simulated spatial misalignment using MONAI Rand3DElastic with Gaussian smoothing parameters and displacement magnitudes of $(16,500)$, $(13,650)$, and $(10,800)$ for mild, moderate, and severe misalignment, respectively. Unless otherwise stated, we used the moderate setting. To simulate through-plane resolution mismatch, we increased the T2 slice thickness from $1$ to $3~\mathrm{mm}$ and resampled the images onto the fixed-image grid. To evaluate robustness to unseen corruptions, we additionally applied Gibbs ringing, motion, and ghosting artifacts to the moving images only at test time using MONAI RandGibbsNoise, the motion simulation method in~\cite{lee2020deep}, and TorchIO RandomGhosting, respectively. We used 63 subjects (30 training, 3 validation, 30 test).

\paragraph{Real-world MRBrainS18 setting.}
For MRBrainS18, we used T1 and FLAIR images to evaluate alignment under native acquisition mismatch~\cite{kuijf2024mr}. The approximately $1\times1\times1~\mathrm{mm}$ 3D T1 images were used as moving images, whereas the $1\times1\times3~\mathrm{mm}$ 2D multi-slice FLAIR images were used as fixed images. The provided T1 images had already been rigidly registered and resampled to the FLAIR space. Nevertheless, residual misalignment remains because of the different through-plane sampling between the two acquisitions. This dataset was therefore used to evaluate alignment under real-world 3D--2D resolution mismatch without pixel-aligned ground truth. We used 30 subjects (20 training, 3 validation, 7 test).

\subsection{Implementation Details}

The synthesis network was a 12-layer U-Net-based encoder--decoder with 264 feature channels at every layer. SWA constructs the CGM after downsampling the fixed slice and moving stack to $1/8$ of their original spatial resolution. The resulting CGM is resized to the spatial resolution of each synthesis feature using nearest-neighbor interpolation. The weights of the PatchNCE, contextual, and adversarial losses were set to $1.5$, $5.0$, and $1.0$, respectively. The batch size was set to 1, and all experiments were conducted on a single NVIDIA RTX A5000 GPU with 24~GB of memory.

\subsection{Comparison Methods and Evaluation Metrics}

\paragraph{Comparison methods.}
The registration baselines included SimpleITK rigid registration, ANTs SyN, ConvexAdam, Anatomix, INNReg, MMreg~\cite{xiao2026learning} trained on our data, and pretrained multiGradICON~\cite{demir2024multigradicon}. We also compared against unsupervised image-synthesis methods, including UNIT~\cite{liu2017unsupervised}, MUNIT~\cite{huang2018multimodal}, SynDiff~\cite{ozbey2023unsupervised}, I2I-Galip~\cite{korkmaz2026i2igalip}, and CRAViM~\cite{zhang2025hybrid}. The same rigidly registered moving images were used across methods, including as unpaired training data for the synthesis baselines.

\paragraph{Evaluation metrics.}
Anatomical alignment was evaluated by applying SynthSeg~\cite{billot2023synthseg} to the fixed image and each output and computing the Dice score and 95th-percentile Hausdorff distance (HD95) averaged across anatomical regions. On IXI, we applied the same percentile normalization protocol across all methods and experimental conditions to account for differences in intensity scale. Each output volume and its aligned T2 reference were normalized independently before computing SSIM, PSNR, and LPIPS~\cite{zhang2018unreasonable} on full axial slices. To assess through-plane consistency, we computed the mean absolute error (MAE) between output and reference first-order $z$-differences within the reference foreground. For MRBrainS18, where pixel-aligned ground truth was unavailable, structural consistency with the fixed FLAIR image was evaluated using Gradient Correlation (GC) and Normalized Mutual Information (NMI). For both datasets, sharpness was measured as the variance of the Laplacian response, where a higher value indicates stronger edges and high-frequency details.

\begin{figure}[t]
\centering
\includegraphics[width=\columnwidth]{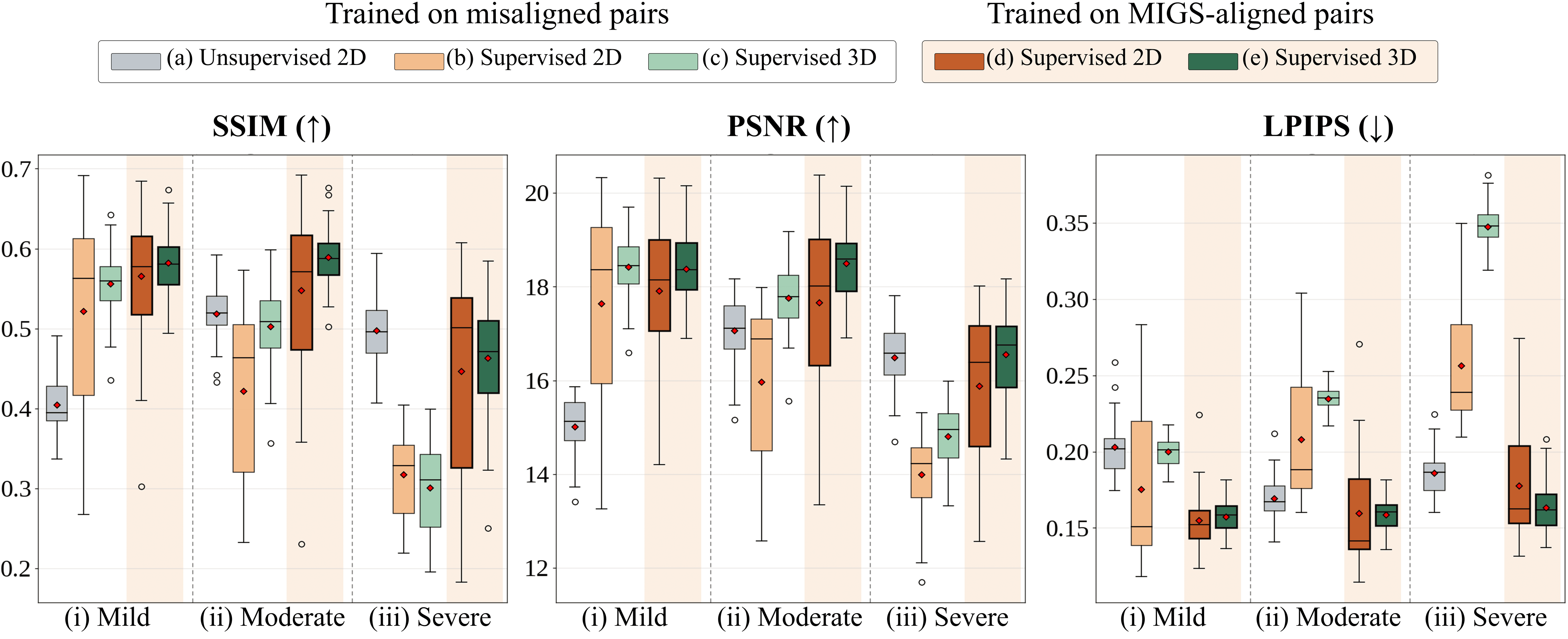}
\caption{Downstream T1-to-T2 synthesis on IXI under mild, moderate, and severe misalignment. ResViT (supervised 2D) and SwinUNETR (supervised 3D) were each trained with either misaligned or MIGS-aligned T2 targets. SynDiff (unsupervised 2D) was trained on misaligned pairs.}

\label{fig:downstream_synthesis_boxplot}
\end{figure}

\begin{figure}[t]
\centering
\includegraphics[width=0.98\columnwidth]{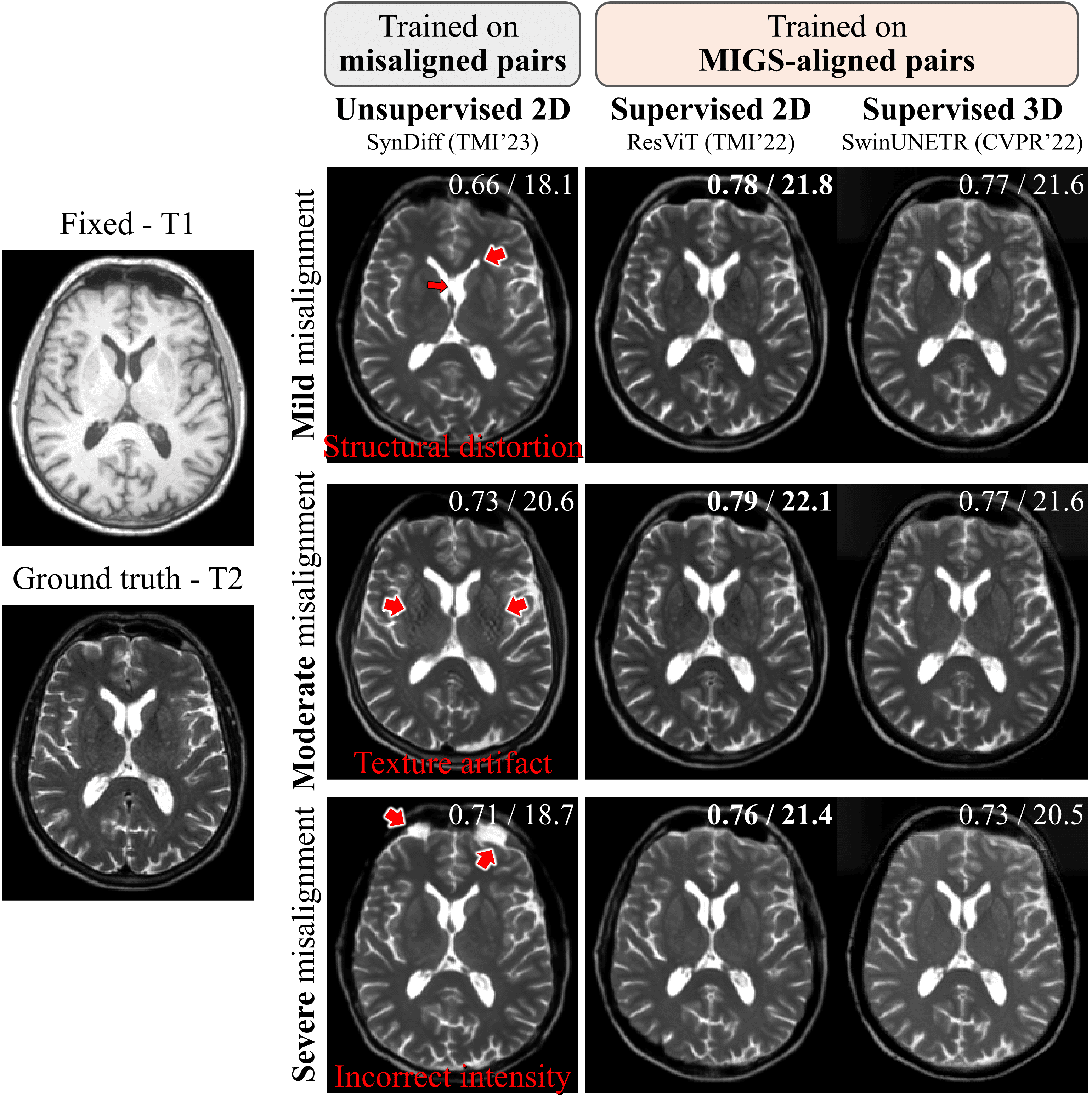}
\caption{Qualitative downstream T1-to-T2 synthesis on IXI under mild, moderate, and severe misalignment. SynDiff was trained on misaligned pairs, and the ResViT and SwinUNETR outputs shown here were obtained with MIGS-aligned T2 targets. Values indicate SSIM/PSNR.}
\label{fig:downstream_synthesis_qualitative}
\end{figure}

\section{Results and Discussion}

\subsection{Controlled Evaluation under Simulated Misalignment and Degradation on IXI}

\paragraph{Alignment accuracy and anatomical consistency.}
The moving T2 images were generated by applying nonlinear misalignment and $3~\mathrm{mm}$ slice-thickness degradation to the reference-aligned T2 images. As shown in Table~\ref{tab:ixi}, MIGS achieved the highest Dice and lowest HD95. Its sharpness (280.1) was also closest to that of the moving image (276.0). In contrast, registration-based methods generally yielded higher LPIPS scores and lower sharpness, possibly because interpolation during spatial transformation can blur fine details in the moving image. Fig.~\ref{fig:ixi_compare}(d-i) further shows that ConvexAdam, which achieved the best Dice and HD95 among the registration baselines, failed to accurately align the lateral ventricle, which has a complex anatomical boundary. Fig.~\ref{fig:ixi_compare}(e-ii) shows through-plane discontinuities in the 2D synthesis outputs. The $z$-difference MAE ($\times 100$) for MIGS with rigid initialization was 6.25, lower than for all five 2D synthesis baselines (7.02--8.30) and close to that of 3D SyN (6.26). As shown in the last two rows of Table~\ref{tab:ixi}, applying ConvexAdam after initial rigid registration reduced the alignment accuracy of MIGS. This suggests that image degradation introduced by deformable registration can propagate to the subsequent synthesis stage.

\paragraph{Robustness to unseen moving-image corruptions.}
To evaluate generalization to unseen corruptions, Gibbs ringing, motion, and ghosting artifacts were applied only to the moving images at test time and were not used during training. Across all four conditions in Table~\ref{tab:artifact_robustness}, MIGS substantially outperformed ConvexAdam in both anatomical alignment with the fixed T1 (Dice) and reconstruction fidelity to the reference-aligned T2 (SSIM, PSNR, and LPIPS). In Fig.~\ref{fig:artifact_simulation}, ConvexAdam either preserves the artifacts in the moving image or fails to align corrupted structures, whereas MIGS suppresses the effects of corruption while producing outputs aligned with the fixed anatomy. These results suggest that using the fixed image as a structural anchor and extracting contrast guidance from the moving image at a coarse spatial scale reduces the transfer of corrupted structural information to the output.

\paragraph{Downstream utility of MIGS-aligned targets.}
We evaluated whether MIGS-aligned targets improve downstream supervised T1-to-T2 synthesis. For both ResViT~\cite{dalmaz2022resvit} (2D) and SwinUNETR~\cite{tang2022self} (3D), we compared two training settings in which the same T1 images were paired with either misaligned or MIGS-aligned T2 targets. SynDiff trained on misaligned pairs served as an unsupervised baseline. As shown in Fig.~\ref{fig:downstream_synthesis_boxplot}, both supervised models were less sensitive to increasing misalignment when trained with MIGS-aligned targets than with misaligned targets. Under severe misalignment, both models trained with MIGS-aligned targets achieved mean scores comparable to those of SynDiff. However, the qualitative examples in Fig.~\ref{fig:downstream_synthesis_qualitative} show more pronounced structural distortions and texture artifacts in SynDiff outputs than in those of either supervised model.

\begin{table}[t]
    \centering
    \begin{minipage}{\columnwidth}
    \centering
    \resizebox{0.90\columnwidth}{!}{
    {\fontsize{7pt}{8pt}\selectfont
    \renewcommand{\arraystretch}{1.2}
    \begin{tabular}{c|cccc}
    \hline
    Methods 
    & Dice $\uparrow$
    & HD95 $\downarrow$
    & \hspace{2pt}GC $\uparrow$
    & \hspace{2pt}NMI $\uparrow$ \\
    \hline

    Moving img
    & 0.82\textsubscript{\tiny $\pm$0.01}
    & 1.74\textsubscript{\tiny $\pm$0.25}
    & 0.472\textsubscript{\tiny $\pm$0.088}
    & 0.376\textsubscript{\tiny $\pm$0.048}\\
    \hline

    SyN
    & 0.73\textsubscript{\tiny $\pm$0.04}
    & 3.09\textsubscript{\tiny $\pm$0.73}
    & 0.440\textsubscript{\tiny $\pm$0.098}
    & 0.383\textsubscript{\tiny $\pm$0.042}\\

    ConvexAdam
    & 0.80\textsubscript{\tiny $\pm$0.02}
    & 1.98\textsubscript{\tiny $\pm$0.26}
    & 0.487\textsubscript{\tiny $\pm$0.114}
    & 0.380\textsubscript{\tiny $\pm$0.045}\\

    Anatomix
    & \textbf{0.80}\textsubscript{\tiny $\pm$0.02}
    & \textbf{1.95}\textsubscript{\tiny $\pm$0.25}
    & 0.483\textsubscript{\tiny $\pm$0.115}
    & 0.376\textsubscript{\tiny $\pm$0.050}\\

    INNReg
    & 0.68\textsubscript{\tiny $\pm$0.09}
    & 2.83\textsubscript{\tiny $\pm$1.81}
    & \textbf{0.515}\textsubscript{\tiny $\pm$0.053}
    & \textbf{0.402}\textsubscript{\tiny $\pm$0.013}\\

    \noalign{\global\arrayrulewidth=0.25pt}
    \cdashline{1-5}[1pt/2pt]
    \noalign{\global\arrayrulewidth=0.4pt}

    Proposed
    & \underline{\textbf{0.84}}\textsubscript{\tiny $\pm$0.00}
    & \underline{\textbf{1.48}}\textsubscript{\tiny $\pm$0.10}
    & \underline{\textbf{0.586}}\textsubscript{\tiny $\pm$0.098}
    & \underline{\textbf{0.411}}\textsubscript{\tiny $\pm$0.045}\\
    \hline

    \end{tabular}
    }
    }
    \caption{Quantitative comparison on MRBrainS18. Underlined bold and bold denote the best and second-best results.}
    \label{tab:mrbrains18}
    \end{minipage}
\end{table}

\begin{figure}[t]
\centering
\includegraphics[width=0.9\columnwidth]{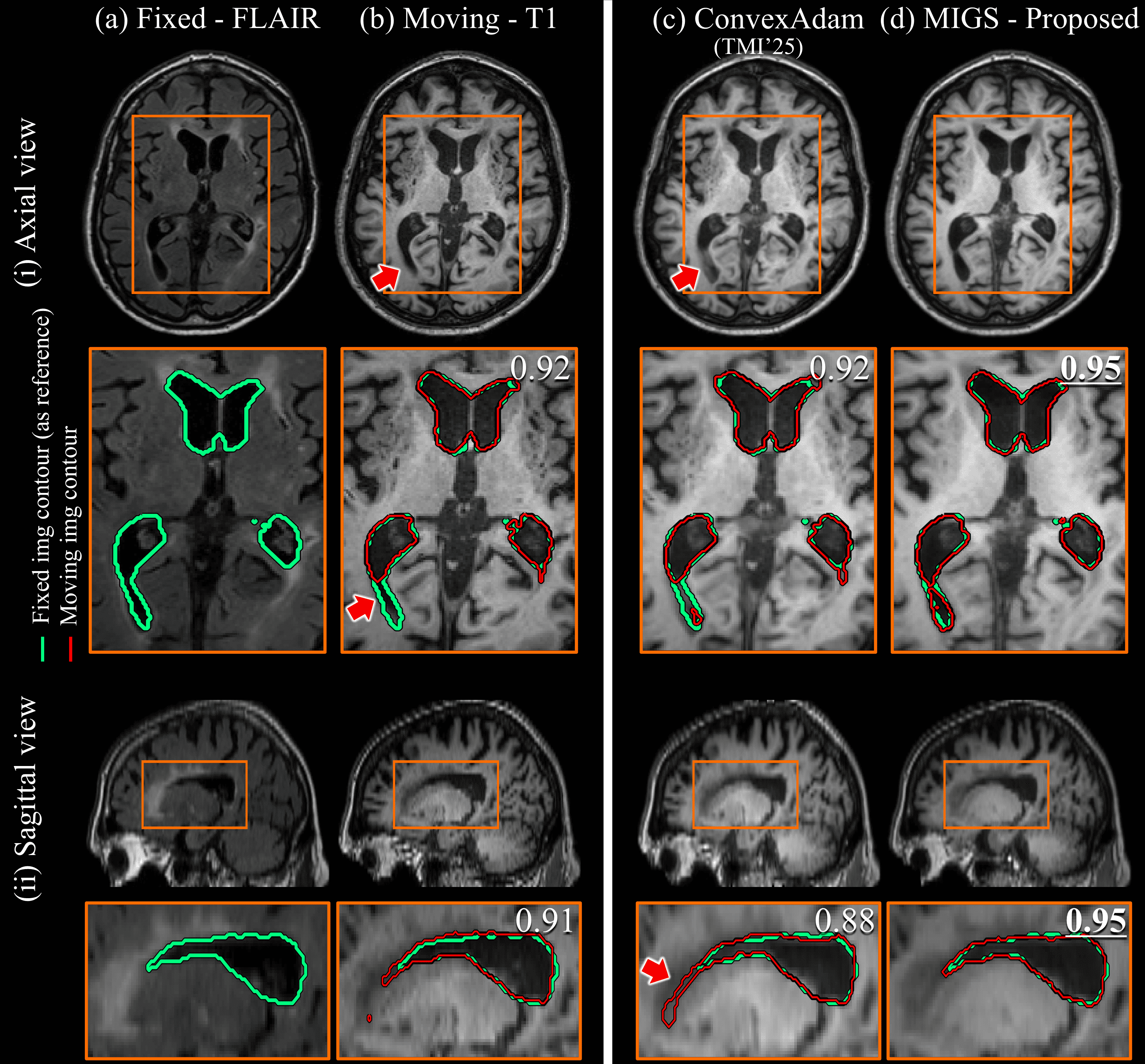}
\caption{Qualitative comparison on MRBrainS18 under real-world through-plane mismatch. (b) shows the moving image after rigid registration, and (c) the ConvexAdam output. Numbers in the zoomed views indicate Dice scores.}
\label{fig:mrbrains18_compare}
\end{figure}

\subsection{Real-World Evaluation on MRBrainS18}
MIGS was further evaluated on MRBrainS18, which exhibits native through-plane resolution mismatch between 3D T1 and 2D multi-slice FLAIR. As shown in Table~\ref{tab:mrbrains18}, MIGS achieved the best performance across all metrics. Fig.~\ref{fig:mrbrains18_compare} further shows that MIGS aligns the lateral ventricle more accurately than ConvexAdam.

\subsection{Ablation Studies on IXI}

\paragraph{Number of adjacent slices.}
Table~\ref{tab:k_comparison} evaluates the contribution of through-plane context by varying the number of moving slices $K$. With $K=1$, SWA constructs the CGM from the center slice. Including adjacent slices ($K=3,5,7$) improved SSIM, PSNR, and LPIPS over $K=1$ ($p<0.001$), supporting the use of through-plane context under residual misalignment. Increasing $K$ beyond 3 did not consistently improve all metrics, so we used $K=3$ in the main experiments.
% Table~\ref{tab:k_comparison} compares performance according to the number of slices $K$ in the moving-image stack. Using adjacent slices generally improved performance over the single-slice setting with $K=1$, with statistically significant gains observed for selected configurations under the paired Wilcoxon signed-rank test. This indicates that through-plane context helps compensate for residual slice mismatch. The optimal value of $K$, however, may vary depending on the slice spacing and acquisition characteristics of the dataset.

% \paragraph{Loss functions.}
% Table~\ref{tab:ablation_loss} presents an ablation study of different combinations of training losses. PatchNCE preserves the fixed-image structure, contextual loss maintains the moving-image appearance, and adversarial loss supports realistic texture generation. We replace contextual loss with a pixel-wise $L_1$ loss in row~5 and a perceptual loss~\cite{johnson2016perceptual} in row~6, which compares VGG features of the output and moving image at the same spatial locations. For sharpness, values closer to that of the moving image (276.0) indicate better preservation. The proposed combination of three losses achieved the most balanced performance, supporting effective self-supervised learning in the absence of pixel-aligned targets.

\paragraph{Moving-image guidance.}
As shown in Table~\ref{tab:ablation_loss_guidance}, the proposed method (a) achieved higher reconstruction fidelity than the model retrained without moving-image guidance (b). Replacing only the moving image with one from another subject at inference (c) caused a larger drop across all three metrics, indicating that subject-specific contrast contributes to reconstruction. Fidelity also decreased when we replaced spatial modulation in MIG Conv with global AdaIN using the same CGM (d) or applied a learned value projection to the downsampled moving-image intensities in SWA (e).

\begin{table}[t]
    \centering
    \begin{minipage}{\columnwidth}
    \centering
    \resizebox{0.73\columnwidth}{!}{
    {\fontsize{7pt}{8pt}\selectfont
    \renewcommand{\arraystretch}{1.05}
    \begin{tabular}{c|ccc}
          $K$ 
          & \hspace{2pt}SSIM $\uparrow$ 
          & \hspace{2pt}PSNR $\uparrow$ 
          & \hspace{2pt}LPIPS ($\times 10$) $\downarrow$ 
          \\
    \hline
          1 &
          0.777\textsubscript{\tiny $\pm$0.030}&
          21.08\textsubscript{\tiny $\pm$0.97}&
          1.161\textsubscript{\tiny $\pm$0.123}\\

          $3^{\dagger}$ &
          0.780\textsuperscript{*}\textsubscript{\tiny $\pm$0.030}&
          21.30\textsuperscript{*}\textsubscript{\tiny $\pm$1.00}&
          1.060\textsuperscript{*}\textsubscript{\tiny $\pm$0.120}\\

          5 &
          \textbf{0.781}\textsuperscript{*}\textsubscript{\tiny $\pm$0.030}&
          \textbf{21.38}\textsuperscript{*}\textsubscript{\tiny $\pm$0.90}&
          1.058\textsuperscript{*}\textsubscript{\tiny $\pm$0.117}\\

          7 &
          0.778\textsuperscript{*}\textsubscript{\tiny $\pm$0.030}&
          21.22\textsuperscript{*}\textsubscript{\tiny $\pm$0.97}&
          \textbf{1.027}\textsuperscript{*}\textsubscript{\tiny $\pm$0.116}\\
    \hline
    \end{tabular}
    }
    }
    \caption{Ablation on the number of moving slices $K$ on IXI. Significance was assessed using Wilcoxon signed-rank tests against $K=1$; $^{*}p<0.001$. $^{\dagger}$ denotes the proposed configuration.}
    \label{tab:k_comparison}
    \end{minipage}
\end{table}

\begin{table}[t]
    \centering
    \begin{minipage}{\columnwidth}
    \centering
    \resizebox{\columnwidth}{!}{%
    {\fontsize{7pt}{8pt}\selectfont
    \renewcommand{\arraystretch}{1.05}
    \begin{tabular}{l|ccc}
          Setting
          & \hspace{2pt}SSIM $\uparrow$
          & \hspace{2pt}PSNR $\uparrow$
          & \hspace{2pt}LPIPS ($\times 10$) $\downarrow$ \\
    \hline
          (a) Same-subject guide$^{\dagger}$
          & \textbf{0.780}\textsubscript{\tiny $\pm$0.030}
          & \textbf{21.30}\textsubscript{\tiny $\pm$1.00}
          & \textbf{1.060}\textsubscript{\tiny $\pm$0.120} \\

          (b) No guide
          & 0.762\textsubscript{\tiny $\pm$0.033}
          & 20.49\textsubscript{\tiny $\pm$1.05}
          & 1.111\textsubscript{\tiny $\pm$0.140} \\

          (c) Guide from another subject
          & 0.741\textsubscript{\tiny $\pm$0.035}
          & 18.95\textsubscript{\tiny $\pm$1.09}
          & 1.289\textsubscript{\tiny $\pm$0.228} \\

          (d) Global AdaIN (same CGM)
          & 0.759\textsubscript{\tiny $\pm$0.035}
          & 20.41\textsubscript{\tiny $\pm$1.01}
          & 1.213\textsubscript{\tiny $\pm$0.174} \\

          (e) Learned value projection
          & 0.772\textsubscript{\tiny $\pm$0.029}
          & 21.01\textsubscript{\tiny $\pm$0.98}
          & 1.103\textsubscript{\tiny $\pm$0.140} \\
    \hline
    \end{tabular}
    }}
    \caption{Effect of moving-image guidance on IXI.
    In the proposed configuration ($^{\dagger}$), the fixed image
    and the moving guide come from the same subject.}
    \label{tab:ablation_loss_guidance}
    \end{minipage}
\end{table}

\section{Conclusion}

MIGS performs secondary alignment through synthesis, using the fixed image as an anatomical reference and a 2.5D moving stack as contrast guidance. Experiments showed improved anatomical alignment on IXI and MRBrainS18, preservation of moving-image sharpness, and robustness to unseen corruptions. Training with MIGS-aligned targets also improved downstream supervised synthesis. These findings support moving-image-guided synthesis as an alternative when acquisition mismatch or corruption limits reliable dense correspondence estimation. However, accurate alignment with the fixed image does not guarantee preservation of structures or subtle lesions visible only in the moving image. Future research should assess and improve their preservation.

% \newpage
\section*{Acknowledgments}
This research was supported by the MSIT (Ministry of Science and ICT), Korea, under the ITRC (Information Technology Research Center) support program (IITP-2022-2020-0-01461) supervised by the IITP (Institute for Information \& Communications Technology Planning \& Evaluation).
This work was supported by the National Research Foundation of Korea (NRF) grant funded by the Korea government (MSIT) (RS-2025-00561616).
This work was also supported by the UST Next-Generation Leader Development Program (Project No. 26G0390).

We thank University Medical Center Utrecht for providing the MRBrainS18 dataset.

\bibliography{aaai2027}


\end{document}

\maketitle

% =========================================================
\section{Additional Ablation Studies on IXI}
% =========================================================
The main paper examines the number of moving slices and the role
of moving-image guidance. Here, we evaluate the training losses
and vary the downsampling factor and spatial window size in
Slice-Window Attention (SWA).

\paragraph{Training losses.}
We removed each loss in turn (Table~\ref{tab:supp_loss_ablation}).
Omitting the contextual loss (CX) caused the largest drops in SSIM
and PSNR. Without the adversarial loss, sharpness fell from 280.1
to 199.1, compared with 276.0 for the moving T2 image. We also
replaced CX with either $L_1$ or the perceptual
loss~\cite{johnson2016perceptual} while keeping PatchNCE and the
adversarial loss fixed. Both replacements reduced SSIM and PSNR
and increased LPIPS. The $L_1$ and perceptual losses compare pixels and
VGG features, respectively, at corresponding locations. CX can
match similar features across locations.

\paragraph{SWA downsampling factor.}
Before computing attention, SWA downsamples the fixed slice and
the moving-image stack by a factor of $d$ along each in-plane
axis. For a fixed window size $u$, increasing $d$ expands the
area covered by the window in the original image. We selected
$d=8$ before this ablation and used it in all main experiments.
Among the factors in Table~\ref{tab:supp_ds_ablation}, $d=32$
yielded the highest mean SSIM and PSNR and the lowest mean LPIPS.
Increasing $d$ from 32 to 64 reduced mean PSNR from 22.47 to
22.11~dB, with little change in SSIM or LPIPS.

\paragraph{Local spatial neighborhood size.}
For a query at location $p$, SWA searches a $u\times u$
neighborhood $\mathcal{N}_u(p)$ in each of the $K$ moving slices,
giving $Ku^2$ candidates. With $u=1$, the search is restricted to
the same in-plane location across slices. Expanding the window
to $3\times3$ increased mean SSIM from 0.774 to 0.780 and mean
PSNR from 21.26 to 21.30~dB (Table~\ref{tab:supp_window_ablation}).
This window also yielded the lowest mean LPIPS. Larger windows
($u=5,7,9$) did not improve any of the three measures of
reconstruction fidelity.

\begin{table}[t]
    \caption{Ablation of training losses on IXI. The full objective
    ($^{\dagger}$) combines PatchNCE (NCE), contextual (CX), and
    adversarial (GAN) losses. Sharpness values closer to that of
    the moving T2 image (276.0) indicate better preservation.}
    \label{tab:supp_loss_ablation}
    \centering
    \resizebox{\columnwidth}{!}{%
    \begin{tabular}{l|cccc}
    \hline
    Loss configuration & SSIM $\uparrow$ & PSNR $\uparrow$
    & LPIPS ($\times 10$) $\downarrow$ & Sharpness \\
    \hline
    NCE + CX + GAN$^{\dagger}$
    & \textbf{0.780}\textsubscript{\tiny $\pm$0.030}
    & \textbf{21.30}\textsubscript{\tiny $\pm$1.00}
    & \textbf{1.060}\textsubscript{\tiny $\pm$0.120}
    & \textbf{280.1}\textsubscript{\tiny $\pm$53.3} \\

    w/o NCE
    & 0.774\textsubscript{\tiny $\pm$0.028}
    & 21.23\textsubscript{\tiny $\pm$0.97}
    & 1.076\textsubscript{\tiny $\pm$0.110}
    & 270.2\textsubscript{\tiny $\pm$54.4} \\

    w/o CX
    & 0.697\textsubscript{\tiny $\pm$0.023}
    & 18.99\textsubscript{\tiny $\pm$0.73}
    & 1.294\textsubscript{\tiny $\pm$0.106}
    & 268.4\textsubscript{\tiny $\pm$41.8} \\

    w/o GAN
    & 0.761\textsubscript{\tiny $\pm$0.030}
    & 20.57\textsubscript{\tiny $\pm$1.00}
    & 1.310\textsubscript{\tiny $\pm$0.118}
    & 199.1\textsubscript{\tiny $\pm$36.7} \\

    CX replaced by $L_1$
    & 0.711\textsubscript{\tiny $\pm$0.024}
    & 19.27\textsubscript{\tiny $\pm$0.95}
    & 1.563\textsubscript{\tiny $\pm$0.132}
    & 159.7\textsubscript{\tiny $\pm$27.1} \\

    CX replaced by $L_{\mathrm{perc}}$
    & 0.686\textsubscript{\tiny $\pm$0.025}
    & 18.32\textsubscript{\tiny $\pm$0.56}
    & 1.418\textsubscript{\tiny $\pm$0.135}
    & 268.1\textsubscript{\tiny $\pm$29.6} \\
    \hline
    \end{tabular}}
\end{table}
\begin{table}[t]
    \caption{
    Effect of the SWA downsampling factor $d$ on IXI.
    We downsample the fixed slice and the moving-image stack
    to $1/d$ of their original height and width before computing
    attention. The dagger ($^{\dagger}$) marks the setting used
    in the main experiments.
    }
    \centering
    \begin{minipage}{\columnwidth}
    \centering
    \resizebox{0.98\columnwidth}{!}{
    {\fontsize{7pt}{8pt}\selectfont
    \renewcommand{\arraystretch}{1.1}
    \begin{tabular}{c|ccc}
    \hline
    Downsampling factor $d$
    & SSIM $\uparrow$
    & PSNR $\uparrow$
    & LPIPS ($\times 10$) $\downarrow$ \\
    \hline

    1
    & 0.706\textsubscript{\tiny $\pm$0.043}
    & 20.57\textsubscript{\tiny $\pm$0.97}
    & 1.058\textsubscript{\tiny $\pm$0.121} \\

    2
    & 0.707\textsubscript{\tiny $\pm$0.043}
    & 20.58\textsubscript{\tiny $\pm$0.97}
    & 1.093\textsubscript{\tiny $\pm$0.126} \\

    4
    & 0.712\textsubscript{\tiny $\pm$0.042}
    & 20.61\textsubscript{\tiny $\pm$0.99}
    & 1.231\textsubscript{\tiny $\pm$0.137} \\

    $8^{\dagger}$
    & 0.780\textsubscript{\tiny $\pm$0.030}& 21.30\textsubscript{\tiny $\pm$1.00}& 1.060\textsubscript{\tiny $\pm$0.120}\\

    16
    & 0.809\textsubscript{\tiny $\pm$0.031}
    & 22.06\textsubscript{\tiny $\pm$0.94}
    & 0.932\textsubscript{\tiny $\pm$0.124} \\ 

    32
    & \textbf{0.813}\textsubscript{\tiny $\pm$0.036}
    & \textbf{22.47}\textsubscript{\tiny $\pm$1.08}
    & \textbf{0.918}\textsubscript{\tiny $\pm$0.121} \\
    
    64
    & 0.812\textsubscript{\tiny $\pm$0.034}
    & 22.11\textsubscript{\tiny $\pm$1.10}
    & 0.921\textsubscript{\tiny $\pm$0.126} \\
    \hline
    \end{tabular}
    }
    }
    \label{tab:supp_ds_ablation}
    \end{minipage}
\end{table}
\begin{table}[!t]
    \caption{
    Effect of the SWA window size $u$ on IXI. Each query
    attends to a $u\times u$ neighborhood centered at the same
    in-plane location in each moving slice. The dagger
    ($^{\dagger}$) marks the setting used in the main experiments.
    }
    \centering
    \begin{minipage}{\columnwidth}
    \centering
    \resizebox{0.98\columnwidth}{!}{
    {\fontsize{7pt}{8pt}\selectfont
    \renewcommand{\arraystretch}{1.1}
    \begin{tabular}{c|ccc}
    \hline
    Neighborhood size $u$
    & SSIM $\uparrow$
    & PSNR $\uparrow$
    & LPIPS ($\times 10$) $\downarrow$ \\
    \hline

    1
    & 0.774\textsubscript{\tiny $\pm$0.029}
    & 21.26\textsubscript{\tiny $\pm$0.86}
    & 1.134\textsubscript{\tiny $\pm$0.128} \\

    $3^{\dagger}$
    & \textbf{0.780}\textsubscript{\tiny $\pm$0.030}& \textbf{21.30}\textsubscript{\tiny $\pm$1.00}& \textbf{1.060}\textsubscript{\tiny $\pm$0.120}\\

    5
    & 0.776\textsubscript{\tiny $\pm$0.028}
    & 21.25\textsubscript{\tiny $\pm$0.82}
    & 1.151\textsubscript{\tiny $\pm$0.128} \\

    7
    & 0.777\textsubscript{\tiny $\pm$0.028}
    & 21.21\textsubscript{\tiny $\pm$0.84}
    & 1.166\textsubscript{\tiny $\pm$0.133} \\

    9
    & 0.772\textsubscript{\tiny $\pm$0.028}
    & 20.91\textsubscript{\tiny $\pm$0.82}
    & 1.193\textsubscript{\tiny $\pm$0.131} \\
    \hline
    \end{tabular}
    }
    }
    \label{tab:supp_window_ablation}
    \end{minipage}
\end{table}

% Queue the two full-width items for the next page.

\begin{table*}[t]
\centering
\begin{minipage}{\textwidth}
\caption{
Region-wise alignment on IXI. We applied SynthSeg to the fixed
T1 image, the moving T2 image, and each method's output. For each
structure, we computed Dice and HD95 using the fixed T1 segmentation
as the reference. Values are means $\pm$ standard deviations across
test subjects. Bold indicates the best mean for each structure
and metric at the precision shown.
}
\centering
\resizebox{\textwidth}{!}{
{\fontsize{7pt}{8pt}\selectfont
\setlength{\tabcolsep}{2.5pt}
\renewcommand{\arraystretch}{1.3}
\begin{tabular}{cc|cc|cc|cc|cc|cc|cc|cc}
\hline
\multirow{2}{*}{Type}
& \multirow{2}{*}{Method}
& \multicolumn{2}{c|}{Cerebral White Matter}
& \multicolumn{2}{c|}{Lateral Ventricle}
& \multicolumn{2}{c|}{Cerebral Cortex}
& \multicolumn{2}{c|}{Thalamus}
& \multicolumn{2}{c|}{Putamen}
& \multicolumn{2}{c|}{Brain-Stem}
& \multicolumn{2}{c}{Hippocampus} \\
&
& Dice $\uparrow$ & HD95 $\downarrow$
& Dice $\uparrow$ & HD95 $\downarrow$
& Dice $\uparrow$ & HD95 $\downarrow$
& Dice $\uparrow$ & HD95 $\downarrow$
& Dice $\uparrow$ & HD95 $\downarrow$
& Dice $\uparrow$ & HD95 $\downarrow$
& Dice $\uparrow$ & HD95 $\downarrow$ \\
\hline

Simulated
& Moving image
& 0.71\textsubscript{\tiny $\pm$0.06}
& 3.68\textsubscript{\tiny $\pm$2.08}
& 0.67\textsubscript{\tiny $\pm$0.15}
& 4.96\textsubscript{\tiny $\pm$5.60}
& 0.63\textsubscript{\tiny $\pm$0.06}
& 3.57\textsubscript{\tiny $\pm$2.58}
& 0.76\textsubscript{\tiny $\pm$0.15}
& 4.66\textsubscript{\tiny $\pm$6.00}
& 0.69\textsubscript{\tiny $\pm$0.13}
& 5.10\textsubscript{\tiny $\pm$4.87}
& 0.80\textsubscript{\tiny $\pm$0.10}
& 4.76\textsubscript{\tiny $\pm$5.12}
& 0.50\textsubscript{\tiny $\pm$0.15}
& 6.33\textsubscript{\tiny $\pm$5.53} \\
\hline

\multirow{2}{*}{Registration}
& Rigid
& 0.78\textsubscript{\tiny $\pm$0.01}
& 2.57\textsubscript{\tiny $\pm$0.27}
& 0.77\textsubscript{\tiny $\pm$0.07}
& 2.60\textsubscript{\tiny $\pm$0.79}
& 0.69\textsubscript{\tiny $\pm$0.02}
& 2.72\textsubscript{\tiny $\pm$0.31}
& 0.81\textsubscript{\tiny $\pm$0.05}
& 2.66\textsubscript{\tiny $\pm$0.79}
& 0.79\textsubscript{\tiny $\pm$0.04}
& 2.16\textsubscript{\tiny $\pm$0.59}
& 0.84\textsubscript{\tiny $\pm$0.08}
& 3.44\textsubscript{\tiny $\pm$5.55}
& 0.72\textsubscript{\tiny $\pm$0.06}
& 2.96\textsubscript{\tiny $\pm$0.72} \\

& ConvexAdam
& 0.85\textsubscript{\tiny $\pm$0.02}
& 1.50\textsubscript{\tiny $\pm$0.37}
& \textbf{0.91}\textsubscript{\tiny $\pm$0.03}
& 1.02\textsubscript{\tiny $\pm$0.08}
& 0.77\textsubscript{\tiny $\pm$0.03}
& 2.03\textsubscript{\tiny $\pm$0.36}
& 0.90\textsubscript{\tiny $\pm$0.03}
& 1.22\textsubscript{\tiny $\pm$0.37}
& 0.87\textsubscript{\tiny $\pm$0.03}
& 1.18\textsubscript{\tiny $\pm$0.27}
& 0.91\textsubscript{\tiny $\pm$0.03}
& 1.74\textsubscript{\tiny $\pm$1.93}
& 0.86\textsubscript{\tiny $\pm$0.04}
& 1.26\textsubscript{\tiny $\pm$0.45} \\
\hline

\multirow{2}{*}{Synthesis}
& SynDiff
& 0.78\textsubscript{\tiny $\pm$0.02}
& 2.16\textsubscript{\tiny $\pm$0.23}
& 0.81\textsubscript{\tiny $\pm$0.05}
& 1.80\textsubscript{\tiny $\pm$0.38}
& 0.70\textsubscript{\tiny $\pm$0.03}
& 2.05\textsubscript{\tiny $\pm$0.14}
& 0.82\textsubscript{\tiny $\pm$0.02}
& 2.12\textsubscript{\tiny $\pm$0.33}
& 0.79\textsubscript{\tiny $\pm$0.02}
& 2.10\textsubscript{\tiny $\pm$0.28}
& 0.87\textsubscript{\tiny $\pm$0.02}
& 1.38\textsubscript{\tiny $\pm$0.36}
& 0.76\textsubscript{\tiny $\pm$0.03}
& 2.07\textsubscript{\tiny $\pm$0.23} \\

& MIGS (Proposed)
& \textbf{0.88}\textsubscript{\tiny $\pm$0.03}
& \textbf{1.13}\textsubscript{\tiny $\pm$0.23}
& \textbf{0.91}\textsubscript{\tiny $\pm$0.03}
& \textbf{0.97}\textsubscript{\tiny $\pm$0.18}
& \textbf{0.82}\textsubscript{\tiny $\pm$0.04}
& \textbf{1.23}\textsubscript{\tiny $\pm$0.33}
& \textbf{0.91}\textsubscript{\tiny $\pm$0.02}
& \textbf{1.06}\textsubscript{\tiny $\pm$0.28}
& \textbf{0.90}\textsubscript{\tiny $\pm$0.02}
& \textbf{1.04}\textsubscript{\tiny $\pm$0.13}
& \textbf{0.94}\textsubscript{\tiny $\pm$0.01}
& \textbf{0.77}\textsubscript{\tiny $\pm$0.42}
& \textbf{0.87}\textsubscript{\tiny $\pm$0.02}
& \textbf{1.16}\textsubscript{\tiny $\pm$0.26} \\
\hline
\end{tabular}
}
}
\label{tab:ixi_keyregions}
\end{minipage}
\end{table*}

\begin{figure*}[!t]
\centering
\includegraphics[width=0.9\textwidth]
{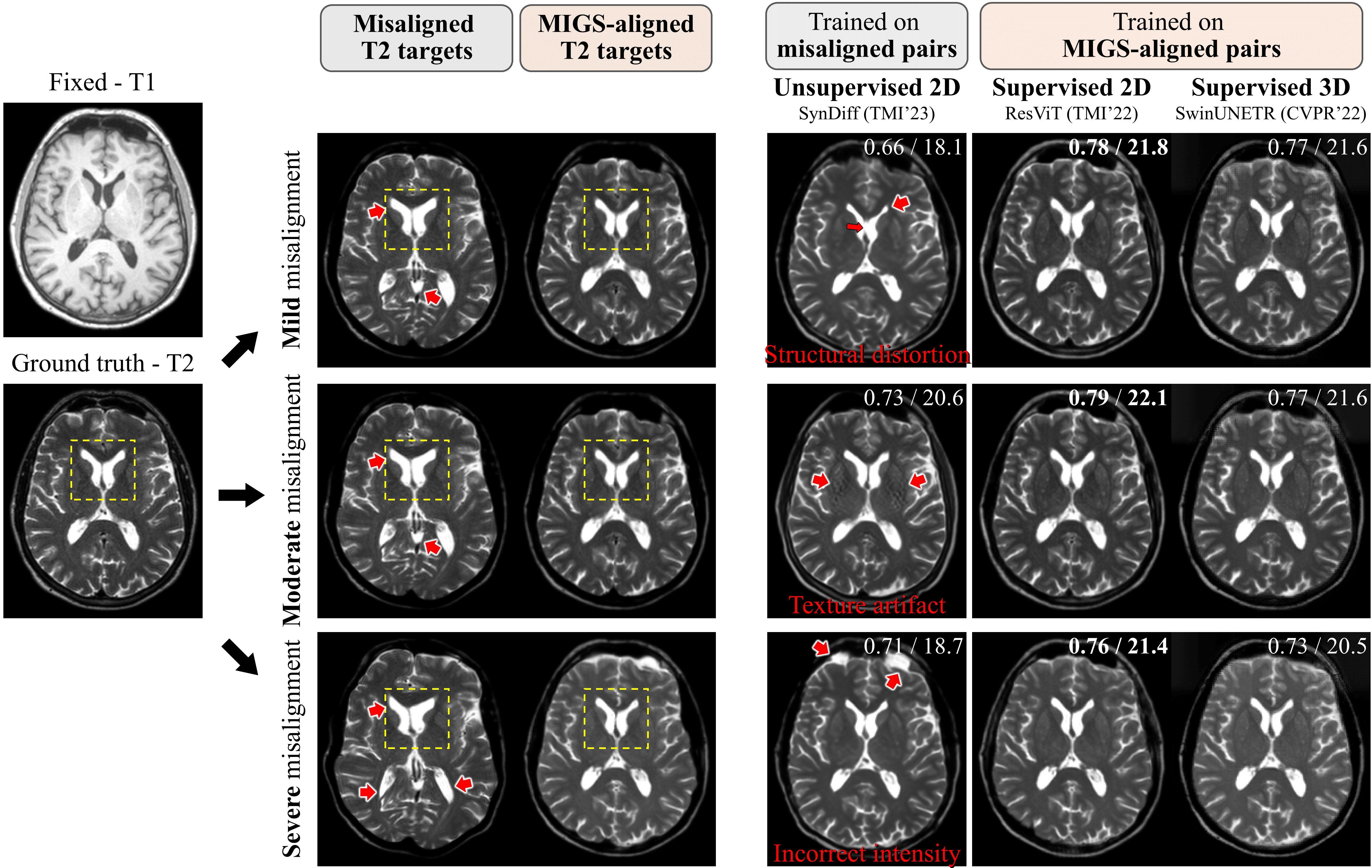}
\caption{
Downstream T1-to-T2 synthesis on IXI. The left column shows the
fixed T1 image and the reference-aligned T2 image. The middle columns
show the T2 targets before and after MIGS alignment under mild,
moderate, and severe misalignment. The three rightmost columns show
outputs from SynDiff (trained on misaligned pairs) and from ResViT
and SwinUNETR (trained on MIGS-aligned pairs). Yellow boxes mark
the lateral ventricles. Red arrows highlight anatomical discrepancies
in the misaligned T2 targets and errors in structure, texture, or
intensity in the SynDiff outputs. The two values in each output panel
denote SSIM and PSNR (dB), respectively.
}
\label{fig:supp_downstream_synthesis}
\end{figure*}

% =========================================================
\section{Additional Region-Wise Evaluation}
% =========================================================

In the main paper, we averaged Dice and HD95 across SynthSeg
regions. Table~\ref{tab:ixi_keyregions} shows the results for
seven individual brain structures on IXI. MIGS achieved the lowest
mean HD95 for all seven structures and the highest mean Dice for
six. For the lateral ventricle, the mean Dice scores for MIGS and ConvexAdam
both rounded to 0.91. MIGS had a lower mean HD95
(0.97 vs.~1.02).

% =========================================================
\section{Downstream T1-to-T2 Synthesis}
% =========================================================

Figure~\ref{fig:supp_downstream_synthesis} extends Fig.~6 of the
main paper by showing the T2 targets before and after MIGS
alignment alongside the downstream outputs. In this example,
the ventricular contours in the MIGS-aligned targets more closely
follow those in the reference T2 image at all three misalignment
levels (yellow boxes). Figure~5 of the main paper compares the
two training conditions separately for ResViT and SwinUNETR.

% Queue the efficiency table before its discussion.

\begin{table*}[t]
\centering
\begin{minipage}{\textwidth}
\caption{
Computational efficiency on the IXI dataset.
Inference time is reported for one 80-slice volume with batch size 1,
and training time is reported for 100 epochs.
Peak inference memory denotes GPU memory and is omitted for CPU-based
methods. The runtime of MIGS excludes data loading and the preceding
rigid-registration step.
}
\centering
\resizebox{0.96\textwidth}{!}{
{\fontsize{7pt}{8pt}\selectfont
\renewcommand{\arraystretch}{1.15}
\begin{tabular}{ccc|cccc}
\hline
Category
& Method
& Device
& Inference params (M)
& Inference / volume (s) $\downarrow$
& Peak inference memory (GiB) $\downarrow$
& Training time (h) \\
\hline

\multirow{4}{*}{\shortstack{Registration\\(3D)}}
& Rigid (SimpleITK)
& CPU
& --
& 11.98
& --
& None \\

& SyN
& CPU
& --
& 53.90
& --
& None \\

& ConvexAdam (TMI'25)
& GPU
& 1.97
& 0.79
& 1.24
& None \\

& Anatomix (ICLR'25)
& GPU
& 5.90
& 2.33
& 2.16
& None \\
\hline

Registration (2D)
& INNReg (ECCV'24)
& GPU
& 1.74
& 10.41
& 0.13
& 40.0 \\
\hline

\multirow{3}{*}{\shortstack{Synthesis\\(2D)}}
& UNIT (NeurIPS'17)
& GPU
& 22.26
& 1.60
& 0.45
& 14.9 \\

& MUNIT (ECCV'18)
& GPU
& 30.02
& 1.12
& 0.51
& 18.0 \\

& SynDiff (TMI'23)
& GPU
& 39.73
& 17.45
& 0.37
& 211.1 \\
\hline

Synthesis (2.5D)
& \textbf{MIGS (Proposed)}
& GPU
& 35.08
& 7.95
& 1.10
& 43.3 \\
\hline
\end{tabular}
}
}
\label{tab:computational_efficiency}
\end{minipage}
\end{table*}

% =========================================================
\section{Computational Efficiency}
% =========================================================

Table~\ref{tab:computational_efficiency} compares the computational
costs of registration and synthesis on IXI. We report wall-clock
times because FLOP estimates can vary across implementations of
custom attention operations and iterative sampling procedures.

The synthesis stage of MIGS took 7.95~s per 80-slice volume on
the GPU. This excludes data loading and the initial rigid
registration, which took 11.98~s on the CPU. SynDiff took 17.45~s
per volume. Over 100 epochs, training time was 79.5\% lower
for MIGS than for SynDiff (43.3 vs.~211.1~h). MIGS
used fewer parameters at inference (35.08M vs.~39.73M) but
had higher peak GPU memory usage (1.10 vs.~0.37~GiB).
ConvexAdam and Anatomix were faster than MIGS and required no
task-specific training.

% =========================================================
\section{Additional Implementation Details}
% =========================================================

\subsection{Network Architecture}

Each encoder stage begins with a $1\times1$ convolution with
stride~2 (Table~\ref{tab:supp_architecture}). In the decoder,
we add the corresponding encoder features elementwise before
each $2\times$ nearest-neighbor upsampling step. The final
skip connection adds the stem features to the decoder output
before refinement. A $3\times3$ convolution followed by
$\tanh$ produces the single-channel output.

\paragraph{Slice-Window Attention (SWA).}
At either end of the volume, we repeat the first or last moving
slice to complete the three-slice stack. We use bilinear
interpolation to downsample the fixed and moving slices
($d=8$), which gives a $16\times16$ grid for each training
crop. The query and key vectors are 16-dimensional.
We initialize the learnable inverse temperature $\tau$ to 10.

\paragraph{MIG Conv.}
We use instance normalization without affine parameters and
initialize the learnable scale of the Gaussian noise to zero.
Each block has its own modulation layers. Within a block,
the $\gamma$ and $\beta$ heads share a 512-channel
representation of the resized contrast guidance map (CGM),
obtained with a $3\times3$ convolution followed by ReLU.
We apply LeakyReLU (negative slope~0.2) after modulation.

\subsection{Training Configuration}

We normalized image intensities to $[-1,1]$ and applied the
same random $128\times128$ crop to the fixed slice and all
moving slices in each sample. We trained in single precision
using Adam with a learning rate of $10^{-4}$,
$(\beta_1,\beta_2)=(0.5,0.999)$, and a weight decay of
$10^{-4}$. The global gradient norm was clipped to 0.5.

% Keep the architecture table with the implementation details.

\begin{table}[t]
\centering
\caption{
Synthesis backbone for a $128\times128$ training crop.
Kernel sizes are listed in order, one per MIG Conv block.
All 12 blocks have 264 output channels.
}
\label{tab:supp_architecture}
\small
\setlength{\tabcolsep}{3pt}
\renewcommand{\arraystretch}{1.1}
\begin{tabular*}{\columnwidth}{@{\extracolsep{\fill}}lccl@{}}
\hline
Stage & Output size & Kernels & Skip source \\
\hline
Stem
& $128\times128$
& $3\times3$
& --- \\

Encoder 1
& $64\times64$
& $1\times1$, $3\times3$
& --- \\

Encoder 2
& $32\times32$
& $1\times1$, $3\times3$
& --- \\

Bottleneck
& $32\times32$
& $3\times3$, $3\times3$
& --- \\

Decoder 1
& $64\times64$
& $3\times3$, $3\times3$
& Encoder 2 \\

Decoder 2
& $128\times128$
& $3\times3$, $3\times3$
& Encoder 1 \\

Refinement
& $128\times128$
& $3\times3$
& Stem \\
\hline
\end{tabular*}
\end{table}

\bibliography{aaai2027}